\documentclass{article}
\usepackage{iclr2027_conference,times}

\usepackage[table]{xcolor}
\definecolor{oursblue}{HTML}{EAF3FB}
\definecolor{oursviolet}{HTML}{F0EDFA}
\usepackage{hyperref}
\hypersetup{
    hidelinks,
    pdftitle={SuBitKV: Sub-Bit KV Cache Compression for Autoregressive Video Generation},
    pdfauthor={Bowen Lin, Zhenghui Guo, Fanjiang Ye, Boyuan Zhang, Sheng Di, Chengming Zhang}
}
\usepackage{url}
\usepackage{graphicx}
\usepackage{wrapfig}
\usepackage{float}
\floatstyle{ruled}
\newfloat{algorithm}{tbp}{loa}
\floatname{algorithm}{Algorithm}
\floatstyle{plain}
\usepackage{capt-of}
\usepackage{booktabs}
\usepackage{multirow}
\usepackage{amsmath}
\usepackage{amssymb}
\usepackage{microtype}

\title{SuBitKV: Sub-Bit KV Cache Compression for Autoregressive Video Generation}

\author{%
Bowen Lin\textsuperscript{1}, Zhenghui Guo\textsuperscript{1}, Fanjiang Ye\textsuperscript{2},\\
\bfseries Boyuan Zhang\textsuperscript{3}, Sheng Di\textsuperscript{4}, Chengming Zhang\textsuperscript{1}\\[0.6em]
\normalfont\textsuperscript{1}University of Houston\quad
\textsuperscript{2}Rice University\\
\normalfont\textsuperscript{3}University of Kentucky\quad
\textsuperscript{4}Argonne National Laboratory
}

\iclrfinalcopy 

\begin{document}

\maketitle
\lhead{Preprint}

\begin{abstract}
Autoregressive video generation relies on a growing key–value (KV) cache to retain information from previous frames, which raises a memory challenge as video length increases. However, retaining the full KV cache at high precision becomes impractical under limited GPU memory. Discarding past states or reducing their precision saves memory but can compromise consistency in appearance, structure, and motion over time. To address this challenge, we introduce SuBitKV, a training-free KV cache compression framework that supports storage below one bit per original KV element. Its key idea is to preserve a low-memory approximation of the retained KV cache as a persistent base, then allocate additional bits across the KV cache within the memory budget to improve reconstruction fidelity. We construct this persistent base using residual vector quantization, which jointly represents the elements of each key or value vector with a small set of compact indices rather than storing each element separately. As the cache grows, SuBitKV reduces these extra bits to stay within budget while retaining the persistent base. Experiments on three video-generation and world-model backbones show a strong memory--quality trade-off. On WorldPlay AR-distilled Wan2.2-5B, SuBitKV achieves $21.42\times$ compression with near-BF16 VBench scores and reaches $30.09\times$ under tighter memory budgets.
\par\smallskip
\noindent Code: \url{https://github.com/linbowen0719-beep/SuBitKV}.
\end{abstract}

\section{Introduction}
\label{sec:introduction}



\begin{wrapfigure}{r}{0.44\textwidth}
    \vspace{0pt}
    \centering
    \includegraphics[width=\linewidth,trim=0bp 3bp 0bp 1bp,clip]{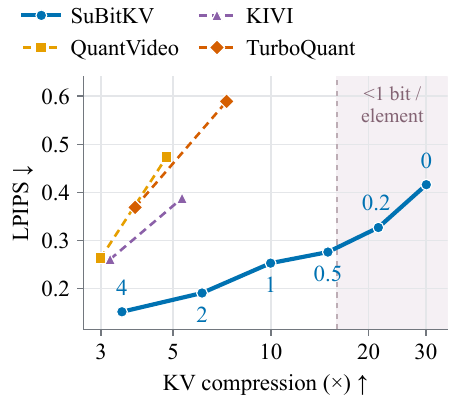}
    \vspace{-12pt}
    \caption{\textbf{Wan2.2 quality--compression trade-off.}
    LPIPS is measured against BF16; labels give SuBitKV's refinement budget $Q$.
    Shading indicates sub-bit storage.}
    \label{fig:lpips_pareto}
\end{wrapfigure}

Recent autoregressive video generators and interactive world models increasingly target long, continuous visual sequences~\citep{wan2025,sun2025worldplay,huang2025selfforcing}. Maintaining coherence requires access to prior states that preserve subjects, scene structure, and motion. These states are stored in the transformer key--value (KV) cache, which serves as visual working memory during generation. As resolution and video length increase, the cache can become a dominant memory cost. Discarding cached states removes their availability to later attention; KV-cache quantization instead uses fewer bits per value while retaining the history.

\begin{figure}[!htbp]
    \vspace{-4pt}
    \centering
    \includegraphics[width=\textwidth,trim=0bp 10bp 0bp 6bp,clip]{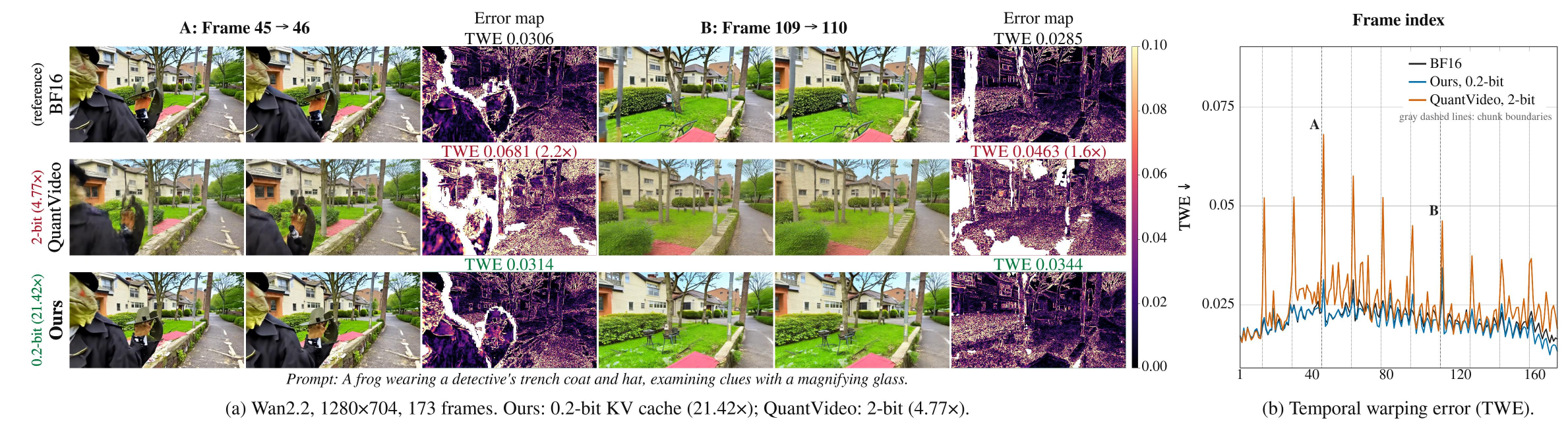}
    \vspace{-15pt}
    \caption{\textbf{Delayed post-boundary discontinuity on Wan2.2.}
    QuantVideo INT2 ($4.77\times$) versus SuBitKV at $Q=0.2$ ($21.42\times$).
    TWE denotes temporal warping error, which is motion-aligned frame error after optical-flow alignment (lower is better); error-map multipliers are relative to BF16.
    Dashed lines mark chunk boundaries.}
    \label{fig:video_quality}
    \vspace{-8pt}
\end{figure}


Existing quantization methods such as KIVI and QuantVideo reduce KV-cache storage to 2 bits per element \citep{liu2024kivi,xi2026quantvideogen}, substantially lowering the cost of retaining history. However, their representations still assign a separate fixed-width code to each cached value. Under a tighter cache budget, this representation reaches a hard limit: once fewer than one bit is available per original KV element on average, even a one-bit code per value exceeds the budget. This makes sub-bit KV-cache compression a distinct representation challenge: how can the full KV cache remain represented when fewer than one bit is available per original element?


Therefore, we propose \textbf{SuBitKV}, a KV-cache compression framework for autoregressive video generation that compresses KV cache below one bit per element while preserving the full visual history. To achieve sub-bit storage, SuBitKV constructs a compact persistent base by jointly representing the elements of each key or value vector with shared codebook indices.
We implement this base using residual vector quantization (RVQ),
preserving an approximation of the full KV history.
SuBitKV uses the remaining capacity within a fixed memory budget to
store truncatable residual refinements, improving KV fidelity without increasing
peak memory usage.
It dynamically allocates refinement bits across chunks, retaining
higher precision early in generation and progressively reducing it
as the cache grows, without re-encoding.
Even when a chunk's residual refinement is removed entirely, its persistent
base remains available to attention.

We evaluate SuBitKV on three backbones: Wan2.2-5B (WorldPlay AR-distilled; hereafter Wan2.2), Self-Forcing-Wan-1.3B, and HY-WorldPlay 8B. On Wan2.2, SuBitKV offers a strong memory--quality trade-off (Fig.~\ref{fig:lpips_pareto}), achieving \(21.42\times\) KV-cache compression with near-BF16 VBench performance and reaching \(30.09\times\) under tighter memory budgets, while incurring less than 3.4\% end-to-end latency overhead. The example in Fig.~\ref{fig:video_quality} shows less delayed post-boundary discontinuity for SuBitKV at $21.42\times$ compression than QuantVideo INT2 at $4.77\times$. Beyond reducing cache storage, these savings enable HY-WorldPlay 8B to generate 189-frame videos on a single 24GB RTX 4090 with negligible quality degradation. SuBitKV lowers the memory barrier to long autoregressive video generation while preserving access to the full visual history.

\section{Background and Motivation}
\label{sec:background_motivation}
\label{sec:related}
\label{sec:understanding}

\paragraph{KV-cache compression.}
\label{sec:history_motivation}
Autoregressive video generators and world models use the KV cache to
condition new frames on earlier content
\citep{huang2025selfforcing,yang2026longlive,zhu2025astra}.
Rolling windows and selective caching control memory by restricting the
history available to attention
\citep{ma2026flowcache,ji2026forcingkv}.
WorldPlay reconstructs historical context to support geometric consistency
\citep{sun2025worldplay}.
Another line of work compresses the retained KV cache.
KIVI adapts quantization to key--value statistics \citep{liu2024kivi},
while TurboQuant combines random rotations with
quantization \citep{zandieh2025turboquant}.
For video generation, QuantVideo uses chunk-specific centroids and
residual refinement \citep{xi2026quantvideogen}.
These methods have advanced low-bit KV-cache compression.
Our focus is on reducing storage further, to less than one bit per element
on average while retaining the full KV history.
This goal requires preserving temporal continuity alongside individual-frame
quality. In our Wan2.2 comparison, for example, the QuantVideo INT2 output
in Fig.~\ref{fig:video_quality} shows an appearance jump between the first two frames after a chunk boundary
despite visually plausible individual frames.
We therefore examine whether recurring structure in the KV cache can support
a more compact representation while preserving the information needed for
continuous generation.

\begin{figure}[!t]
    \vspace{-4pt}
    \centering
    \includegraphics[width=\textwidth,trim=0bp 0bp 0bp 5bp,clip]{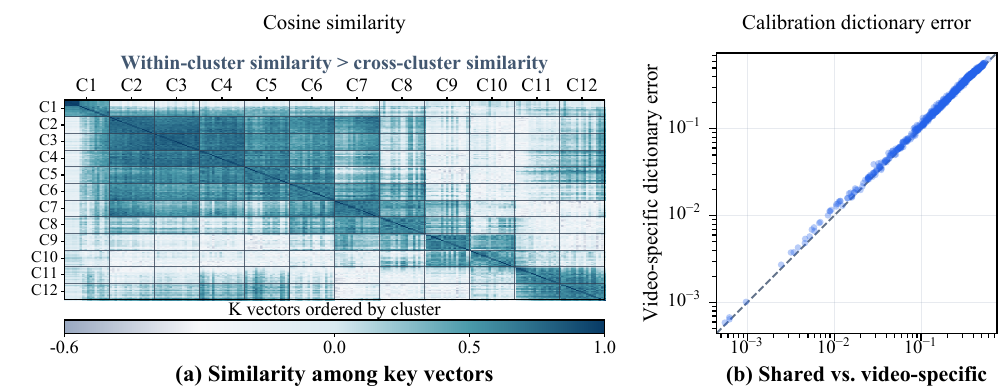}
    \vspace{-15pt}
    \caption{\textbf{Key similarity and dictionary reuse.}
    (a) Pairwise cosine similarity of key vectors ordered by $k$-means
    clusters, labeled $C_1$--$C_{12}$.
    (b) Reconstruction error on the same video using shared calibration
    and video-specific dictionaries; the dashed diagonal marks equal error.}
    \label{fig:shared_structure}
    \vspace{-10pt}
\end{figure}

\paragraph{Shared vector structure.}
\label{sec:shared_redundancy}
Vector quantization jointly represents the elements of a KV vector using compact codebook
indices \citep{kumar2024rvqkv}.
This approach can reduce storage per element, but its accuracy depends on
whether a small dictionary captures the vectors encountered during generation.
Figure~\ref{fig:shared_structure}(a) shows stronger within-cluster directional similarity, suggesting recurring patterns that compact codebook indices can represent.
Panel (b) tests reuse: a calibration dictionary gives reconstruction error
comparable to a video-specific dictionary on the same video.
This motivates dictionaries shared across videos, but separate for each
layer, attention head, and tensor type.
The remaining reconstruction error motivates allocating additional
precision within the memory budget.

\paragraph{Progressive precision.}
\label{sec:progressive_redundancy}
Progressive quantization improves memory utilization by adapting precision
as the KV cache grows.
PM-KVQ progressively lowers KV bit-widths and assigns higher precision to
more sensitive transformer blocks \citep{liu2025pmkvq}, allowing the smaller cache early in generation to use otherwise idle memory.
Its precision schedule operates on per-element codes with bit-widths
from 16 down to 2.
Embedded image coding and nested quantization encode information at
multiple precision levels, allowing refinement bits to be discarded
to reduce storage \citep{said1996spiht,skodras2001jpeg2000,nair2025matquant}.
In SuBitKV, refinement bits encode the residual relative to a persistent
sub-bit base, which remains available to attention when
residual precision reaches zero.
This lets us use spare memory to improve reconstruction accuracy and
later reclaim it without removing historical KV vectors.

\section{Method}
\label{sec:method}

\label{sec:method_overview}

\begin{figure}[!t]
    \vspace{-4pt}
    \centering
    \includegraphics[width=\linewidth,trim=0bp 0bp 0bp 1bp,clip]{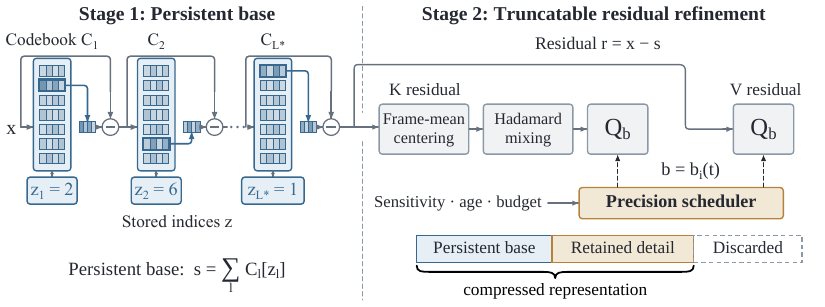}
    \vspace{-15pt}
    \caption{\textbf{SuBitKV overview.}
    Stage~1 stores indices $\mathbf{z}$ into shared codebooks whose selected
    entries sum to the persistent base $\mathbf{s}$.
    Stage~2 encodes $\mathbf{r}=\mathbf{x}-\mathbf{s}$ as truncatable refinements,
    with key-only conditioning.
    Dashed arrows indicate the scheduler-assigned precision $b=b_i(t)$ for
    both quantization paths.
    The brace groups the persistent base and retained refinement into the
    compressed representation, excluding discarded bits.
    Attention reconstructs $\hat{\mathbf{x}}_b=\mathbf{s}+Q_b(\mathbf{r})$,
    where $Q_b$ decodes the retained refinement and $Q_0=0$.
    }
    \label{fig:method_overview}
    \vspace{-10pt}
\end{figure}

Based on the insights in Section~\ref{sec:background_motivation}, we introduce SuBitKV, a sub-bit KV-cache compression
framework for autoregressive video generation.
Figure~\ref{fig:method_overview} illustrates the dataflow of SuBitKV.
For each cached key or value vector $\mathbf{x}$, let $\mathbf{s}$ denote
its \emph{persistent base}: a fixed approximation of $\mathbf{x}$ with
the same dimension. Stage~1 constructs $\mathbf{s}$ by summing entries
selected from offline-shared codebooks $\{\mathcal{C}_l\}$ and stores
their indices $\mathbf{z}$, rather than an additional dense copy of $\mathbf{s}$.
Stage~2 encodes the remaining residual $\mathbf{r}=\mathbf{x}-\mathbf{s}$
as a truncatable refinement.
At chunk-admission step $t$, the precision scheduler assigns each cached
chunk $i\le t$ a nominal residual precision $b_i(t)$ based on sensitivity
and age, subject to the memory budget. This precision controls both K
and V refinements.
As new chunks enter the cache, earlier refinements are truncated as needed
without re-encoding, while the stored indices and corresponding bases
remain unchanged.
When attention reads the cache, codebook lookup and summation recover
$\mathbf{s}$, and the decoded residual refinement is added to reconstruct
$\mathbf{x}$ approximately.

\subsection{Depth-Adaptive Persistent Base}
\label{sec:method_rvq}

To store the full KV history at a sub-bit rate, we cannot assign quantization bits to each KV element independently: even one bit per element already exceeds the target rate. Figure~\ref{fig:shared_structure} shows that KV vectors share similar patterns and that dictionaries learned from calibration videos can be reused across videos. This motivates us to represent each complete KV vector jointly using indices into shared dictionaries, spreading the index cost across all its elements. However, adding more stages improves reconstruction but also increases the indices that must be stored throughout generation. We thus propose a \textbf{depth-adaptive persistent base} that keeps adding stages only when they provide enough reconstruction gain.

We jointly encode each key or value across its full channel dimension
within an attention head, without channel partitioning. Each dictionary
entry, called a prototype, has the same dimension as the vector; selected
prototypes are summed to approximate it, spreading their index cost across
its elements. We learn the dictionaries offline from complete calibration
vectors sampled separately for each layer, attention head, and tensor type.
The first dictionary is formed by $k$-means centers, and subsequent
dictionaries are learned from residuals left by preceding stages.
The video generation model remains unchanged, and the dictionaries
are fixed and reused across videos.

During generation, we construct the persistent base using residual vector
quantization (RVQ) with the frozen dictionaries~\citep{kumar2024rvqkv}.
For a KV vector $\mathbf{x}$, let $\mathbf{r}^{(l-1)}$ denote the
remaining error before stage $l$, starting with
$\mathbf{r}^{(0)}=\mathbf{x}$.
The stage selects a prototype from dictionary
$\mathcal{C}_l=\{\mathbf{c}^{(l)}_k\}_{k=1}^{K}$:
\begin{equation}
 z_l=\arg\min_{k\in\{1,\ldots,K\}}
 \|\mathbf{r}^{(l-1)}-\mathbf{c}^{(l)}_k\|_2^2,
 \qquad
 \mathbf{r}^{(l)}
 =\mathbf{r}^{(l-1)}-\mathbf{c}^{(l)}_{z_l}.
 \label{eq:rvq}
\end{equation}
After the selected number of stages $L^\star$, the stored indices
reconstruct the persistent base as
$\mathbf{s}=\sum_{l=1}^{L^\star}\mathbf{c}^{(l)}_{z_l}$.
Subsequent attention reads reuse these indices without repeating
the prototype selection.

To select the retained depth, we measure each stage's reduction in
residual MSE as a fraction of the previous stage's MSE.
Each stage adds a nominal index rate of $R_s=\log_2 K/d$ bits per
element, where $d$ is the full per-head vector dimension.
Using the Gaussian rate--distortion relation as a reference,
we set the stopping threshold to
\begin{equation}
    \tau = 1-\lambda 2^{-2R_s},
    \label{eq:rvq_stopping_threshold}
\end{equation}
where $\lambda$ scales the Gaussian remaining-distortion reference
$2^{-2R_s}$.
We stop when the relative MSE reduction falls below $\tau$ for two
consecutive stages, subject to preset minimum and maximum stage counts.
For each new chunk, we choose the depth for keys and values
separately in each layer.
The selected depth and indices then remain fixed, so later precision
changes modify only the residual refinement while retaining the same
persistent base.

\subsection{KV-Aware Truncatable Refinement}
\label{sec:method_residual}

Building on the compact persistent base in Section~\ref{sec:method_rvq},
we use the remaining memory budget to improve KV reconstruction by retaining
residual detail. As new chunks enter the cache, more of the budget is needed
for their bases, leaving less room for these residuals. This requires the
stored residual representation itself to support precision reduction:
independently quantized bit-widths would otherwise require historical
residuals to be re-encoded. We therefore propose \textbf{KV-aware truncatable
refinement}, which reconstructs lower precision directly from shorter
prefixes of the stored codes:
\begin{equation}
 \hat{\mathbf{x}}_b
 =\underbrace{\mathbf{s}}_{\text{persistent base}}
 +\underbrace{Q_b\!\left(\mathbf{x}-\mathbf{s}\right)}_{\text{truncatable refinement}} .
 \label{eq:hybrid_representation}
\end{equation}
Here, $\mathbf{x}$ is the original KV vector, $\mathbf{s}$ its persistent
base defined in Section~\ref{sec:method_rvq}, and $\hat{\mathbf{x}}_b$ its
reconstruction at nominal residual precision $b$. The decoder $Q_b$ uses
$Q_b^K$ for keys and $Q_b^V$ for values, with $Q_0=0$ for base-only
reconstruction.

To recover lower precision directly from stored data, each retained
prefix identifies a coarser interval of the original quantization grid.
For each complete residual vector, we store a positive scale $a$.
Let $b_0$ denote the initial code bit-width. For a value residual element
$r$, the initial code is $c=q-q_{\min}$, where $q$ is obtained by rounding
and clipping $r/a$ to $2^{b_0}$ consecutive integer levels starting at
$q_{\min}$. Thus, $c\in\{0,\ldots,2^{b_0}-1\}$.
Retaining the first $b$ most significant bits gives
$p_b=\lfloor c/s_b\rfloor$, where $s_b=2^{b_0-b}$.
This prefix identifies $s_b$ adjacent grid levels, whose midpoint gives
the reconstruction:
\begin{equation}
 Q_b^V(r)=a\left(q_{\min}+s_b p_b+\frac{s_b-1}{2}\right),
 \qquad 1\le b\le b_0.
 \label{eq:v_prefix_midpoint}
\end{equation}
Lower-precision reconstructions therefore reuse the same stored code
and scale, without a new quantization pass.

\begin{wrapfigure}{r}{0.44\textwidth}
    \centering
    \includegraphics[width=\linewidth]{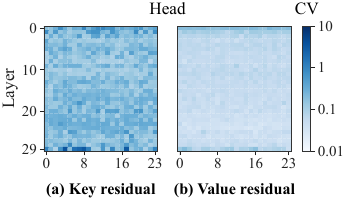}
    \vspace{-12pt}
    \caption{\textbf{Base-residual energy variation.}
    Each cell shows the channel-energy CV (standard deviation / mean)
    for one layer and head. Darker colors indicate greater unevenness
    on a shared logarithmic scale.}
    \label{fig:kv_energy}
\end{wrapfigure}
Truncatability alone does not address the different residual statistics
of K and V. Figure~\ref{fig:kv_energy} shows that key residuals generally
have more uneven channel energy than value residuals.
With one scale per vector, channels with different energy levels share
the same quantization step. We therefore condition keys before applying
the prefix quantizer: we subtract the spatial mean within each latent
frame and apply a signed Hadamard transform over the full per-head
channel dimension to spread the remaining energy more evenly
\citep{ashkboos2024quarot}. Value residuals use the prefix quantizer directly.

For a fixed layer and attention head, let $\mathbf{r}_{K,j}$ be the base
residual of spatial token $j$ in latent frame $f$,
$\widetilde{\boldsymbol{\mu}}_f$ the stored per-channel mean over that
frame's spatial tokens, and $\mathbf{R}$ the orthogonal signed Hadamard
transform. The transformed residual $\mathbf{y}_{K,j}$ and its
reconstruction are
\begin{equation}
 \begin{aligned}
 \mathbf{y}_{K,j}
 &=\mathbf{R}(\mathbf{r}_{K,j}-\widetilde{\boldsymbol{\mu}}_f),\\
 Q_b^K(\mathbf{r}_{K,j})
 &=\widetilde{\boldsymbol{\mu}}_f+
   \mathbf{R}^{\top}Q_b^V\!\left(\mathbf{y}_{K,j}\right),
 \qquad 1\le b\le b_0.
 \end{aligned}
 \label{eq:k_conditioning}
\end{equation}
Here, $Q_b^V$ acts elementwise using the transformed key vector's own
scale, grid parameters, and code prefixes; the superscript $V$ identifies
the shared quantizer, not its input type.
The transpose $\mathbf{R}^{\top}$ reverses the transform, and adding
$\widetilde{\boldsymbol{\mu}}_f$ restores the mean.

The scale and, for K, the frame mean remain fixed across positive-precision
prefixes. Reducing $b$ therefore reuses the stored representation without
refitting these fields or recomputing the persistent base.
At $b=0$, we set $Q_0^K=Q_0^V=0$ and remove all residual codes, scales,
and K means. Refinement storage can thus be reclaimed completely while
the historical KV state remains represented by its unchanged persistent base.

\subsection{Time-Adaptive Refinement Allocation}
\label{sec:method_scheduler}

Early in generation, a small cache leaves room for finer refinements.
As new chunks arrive, their persistent bases take up more capacity.
SuBitKV uses an offline schedule to reduce refinement precision over time,
preserving every historical base. Online generation follows this schedule
through prefix truncation.

For a horizon of $N$ equally sized chunks, the refinement allowance $Q$
sets the resident-cache budget:
\begin{equation}
 B_{\mathrm{cache}}
 =N\left(M_{\mathrm{base}}+\frac{Q}{16}M_{BF16}\right)
   +M_{\mathrm{codebook}}.
 \label{eq:memory_budget}
\end{equation}
Here, $M_{\mathrm{base}}$ and $M_{BF16}$ are the per-chunk base and BF16
storage costs; shared codebooks are counted once.
With workspace reservation $W$, the execution budget is
$B=B_{\mathrm{cache}}+W$.
At admission $t$, $F(t)$ reserves the resident bases, shared storage,
and workspace, leaving $C(t)=B-F(t)$ for refinements.

Offline replay estimates chunk importance $w_i(t)$ and distortion $D(b)$
at each supported precision $b\in\mathcal{S}=\{16,8,4,3,2,1,0\}$.
The cost $M_i(b)$ includes refinement codes and metadata;
$M_i(0)=0$ leaves the base only, and $M_i(16)$ counts BF16 KV.
Algorithm~\ref{alg:refinement_allocation} uses dynamic programming to
allocate the available capacity according to these calibrated profiles.
Existing chunks can retain or lower their precision; each incoming chunk
can start at any supported precision.

\begin{algorithm}[!htbp]
\caption{Offline scheduling and online cache updates}
\label{alg:refinement_allocation}
{\small
\begin{tabular}{@{}r@{\quad}p{0.93\linewidth}@{}}
& \textbf{Inputs:} horizon $N$, budget $B$, precisions $\mathcal{S}$,
importance $w_i(t)$, distortion $D(b)$, reserved costs $F(t)$,
refinement costs $M_i(b)$. \\
& \textbf{Offline schedule construction} \\
1 & \textbf{for} $t=1,\ldots,N$ \textbf{do} \\
2 & \quad $C\gets B-F(t)$ \\
3 & \quad $\mathcal{A}_i\gets\{b\in\mathcal{S}:b\le b_i(t-1)\}$ for $i<t$ \\
4 & \quad $\mathcal{A}_t\gets\mathcal{S}$ \\
5 & \quad $\mathbf{b}(t)\gets
\operatorname{DPAllocate}(C,\{\mathcal{A}_i\},\{w_i(t)\},D,\{M_i\})$ \\
6 & \quad \textbf{if} no feasible allocation exists: reject budget and stop \\
7 & \quad Store $\mathbf{b}(t)$ \\
& \textbf{Online generation} \\
8 & \textbf{for each} admission $t\le N$ \textbf{do} \\
9 & \quad Read the stored allocation $\mathbf{b}(t)$ \\
10 & \quad Truncate existing refinements to their target precisions \\
11 & \quad Construct the incoming RVQ base and selected refinement once \\
12 & \quad Install the incoming representation; retain every historical base \\
13 & \quad Decode retained representations using reserved workspace \\
14 & \quad Check actual cache and workspace usage against $B$ \\
\end{tabular}
}
\end{algorithm}

$\operatorname{DPAllocate}$ minimizes calibrated attention-weighted distortion
within the remaining capacity (Appendix~\ref{app:allocation_procedure}).
The schedule is computed once for each backbone, horizon, and budget, then
reused across prompts. A shorter generation uses its first $T\le N$ rows.
Figure~\ref{fig:scheduling_behavior} illustrates the resulting precision
and storage trajectories.

\section{Experiments}
\label{sec:experiments}

\subsection{Experimental Setup}
\label{sec:exp_setup}

\noindent\textbf{Models and generation settings.}
We evaluate Wan2.2-5B (WorldPlay AR-distilled)~\citep{wan2025,sun2025worldplay},
HY-WorldPlay 8B~\citep{sun2025worldplay}, and
Self-Forcing-Wan-1.3B~\citep{huang2025selfforcing}.
Wan2.2 and Self-Forcing use causal attention across chunks with persistent
historical KV; SuBitKV calibrates the codec offline without generator fine-tuning.
Wan2.2 uses the WorldPlay four-step distilled sampler with guidance scale 1;
Self-Forcing uses the four-step DMD sampler with EMA weights.
Appendix~\ref{sec:appendix_protocol} details checkpoints, generation layouts,
conditioning, and measurement scopes.

\noindent\textbf{Evaluation data.}
We use MovieGenVideoBench~\citep{polyak2024movie}. Calibration uses 20 prompts unless otherwise stated;
Figure~\ref{fig:calibration_scaling} reports calibration-size sensitivity. Excluding the 20 calibration prompts
and 10 prompts reserved for earlier experiments from the 1003-prompt benchmark
leaves a 973-sample held-out split shared by all three models. For HY-WorldPlay, each
text prompt is paired with the first frame of the corresponding MovieGen video
as its image condition.

\noindent\textbf{Metrics.}
PSNR, SSIM~\citep{wang2004ssim}, and LPIPS~\citep{zhang2018lpips} compare against same-seed BF16 generations, excluding
uncompressed prefixes. VBench~\citep{huang2024vbench} scores (0--1 scale) cover subject
consistency, background consistency, imaging quality, and aesthetic quality.

\noindent\textbf{Delayed post-boundary discontinuity.}
\label{sec:bmae}
Following motion-warped temporal evaluation~\citep{lai2018blind}, we use
Temporal Warping Error (TWE) to measure the second-frame appearance jump after
each chunk boundary. We evaluate the fixed $(e_k+1,e_k+2)$ transition without
window maximization, excluding the first chunk, and average results over the held-out videos per setting. The tables
also report percentage change from BF16; Appendix~\ref{sec:bmae_protocol}
gives the full protocol.

\noindent\textbf{Baselines.}
QuantVideo~\citep{xi2026quantvideogen}, TurboQuant~\citep{zandieh2025turboquant}, and
KIVI~\citep{liu2024kivi} adapters share a common retention policy, prompts, seeds,
and generation settings; each admitted history chunk is quantized once.
Table~\ref{tab:appendix_protocol} summarizes the common evaluation protocol. Throughout the evaluation,
cache accounting covers dynamic KV, shared codebooks, scales, predictors,
cache metadata, and peak cache-related quantization/dequantization workspace
(Appendix~\ref{sec:appendix_memory_accounting}).

\noindent\textbf{Implementation.}
Compression precedes positional encoding. We use layer--head-specific 64-entry
INT4 RVQ codebooks over the full per-head vector, with adaptive depth from
4--16 stages using Eq.~\eqref{eq:rvq_stopping_threshold}. Q denotes the
residual-bit allowance rather than the effective cache-memory rate.
Layer--head precision routing is determined offline from calibration statistics.
Appendix~\ref{app:algorithm} and Appendix~\ref{sec:appendix_protocol}
give the codec, calibration, schedule-reuse, and hardware details.

\subsection{Main Results}
\label{sec:main_results}

\begin{table}[!t]
\vspace{-\abovecaptionskip}
\centering
\caption{\textbf{KV-cache compression on Wan2.2 and HY-WorldPlay.}
TWE evaluates the first adjacent-frame pair inside the next chunk, i.e.\ $(e+1,e+2)$, excluding the first chunk; lower is better.
Configurations denote nominal quantization settings for baselines and the
residual-budget parameter $Q$ for SuBitKV. Compression ratios include shared
codebooks, metadata, and cache-related workspace.
Change is the percentage change in TWE from BF16; negative values indicate lower error.
Dashes in BF16 reconstruction columns omit self-comparisons because BF16
is the reference.}
    \label{tab:main_results}
\par\vspace{2pt}
{\fontsize{8.0}{9.0}\selectfont
\setlength{\tabcolsep}{1.8pt}
\renewcommand{\arraystretch}{0.92}
\begin{tabular*}{\textwidth}{@{\extracolsep{\fill}}lccccccccccc@{}}
\toprule
& & & \multicolumn{3}{c}{Reconstruction} & \multicolumn{4}{c}{VBench} & \multicolumn{2}{c}{Temporal} \\
\cmidrule(lr){4-6}\cmidrule(lr){7-10}\cmidrule(lr){11-12}
\textbf{Method}
& Config.
& \shortstack{Comp. $\uparrow$}
& \shortstack{PSNR $\uparrow$}
& \shortstack{SSIM $\uparrow$}
& \shortstack{LPIPS $\downarrow$}
& \shortstack{Subj. $\uparrow$}
& \shortstack{Bkg. $\uparrow$}
& \shortstack{Img. $\uparrow$}
& \shortstack{Aes. $\uparrow$}
& \shortstack{TWE $\downarrow$}
& \shortstack{Change $\downarrow$} \\
\midrule

\multicolumn{12}{l}{\textit{Wan2.2-5B}} \\[0pt]
BF16 & BF16 & 1.00$\times$ & -- & -- & -- & .866 & .897 & .757 & .562 & 0.0200 & $0.0\%$ \\
QuantVideo & INT4 & 2.99$\times$ & 19.59 & .684 & .263 & .867 & .897 & .758 & .562 & 0.0201 & $+0.4\%$ \\
KIVI & INT4 & 3.20$\times$ & 19.73 & .689 & .261 & .867 & .897 & .757 & .562 & 0.0201 & $+0.4\%$ \\
TurboQuant & K4/V4 & 3.82$\times$ & 15.92 & .538 & .369 & .868 & .898 & .756 & .565 & 0.0210 & $+4.9\%$ \\
\rowcolor{oursblue}
\textbf{SuBitKV} & $Q=4$ & \textbf{3.48$\times$} & \textbf{27.60} & \textbf{.851} & \textbf{.152} & .866 & .897 & .757 & .562 & 0.0200 & $+0.1\%$ \\
\rowcolor{oursblue}
\textbf{SuBitKV} & $Q=2$ & \textbf{6.14$\times$} & \textbf{24.09} & \textbf{.793} & \textbf{.191} & .866 & .897 & .757 & .562 & 0.0202 & $+1.0\%$ \\
\rowcolor{oursblue}
\textbf{SuBitKV} & $Q=1$ & \textbf{9.98$\times$} & \textbf{20.82} & \textbf{.703} & \textbf{.253} & .865 & .896 & .756 & .562 & 0.0212 & $+5.8\%$ \\
\cmidrule(lr){1-12}
QuantVideo & INT2 & 4.77$\times$ & 13.94 & .435 & .473 & .853 & .888 & .738 & .562 & 0.0250 & $+24.9\%$ \\
KIVI & INT2 & 5.33$\times$ & 15.24 & .517 & .388 & .867 & .897 & .752 & .560 & 0.0218 & $+8.9\%$ \\
TurboQuant & K2/V2 & 7.31$\times$ & 12.88 & .354 & .589 & .798 & .863 & .642 & .494 & 0.0284 & $+41.7\%$ \\
\rowcolor{oursviolet}
\textbf{SuBitKV} & $Q=0.5$ & \textbf{14.98$\times$} & \textbf{20.19} & \textbf{.673} & \textbf{.276} & .864 & .895 & .754 & .563 & 0.0223 & $+11.3\%$ \\
\rowcolor{oursviolet}
\textbf{SuBitKV} & $Q=0.2$ & \textbf{21.42$\times$} & \textbf{18.32} & \textbf{.610} & \textbf{.327} & .859 & .892 & .752 & .563 & 0.0231 & $+15.4\%$ \\
\rowcolor{oursviolet}
\textbf{SuBitKV} & $Q=0$ & \textbf{30.09$\times$} & \textbf{16.30} & \textbf{.513} & \textbf{.416} & .841 & .883 & .754 & .556 & 0.0280 & $+40.1\%$ \\

\midrule

\multicolumn{12}{l}{\textit{HY-WorldPlay 8B}} \\[0pt]
BF16 & BF16 & 1.00$\times$ & -- & -- & -- & .852 & .918 & .594 & .526 & 0.0109 & $0.0\%$ \\
QuantVideo & INT4 & 3.30$\times$ & 26.53 & .823 & .201 & .852 & .918 & .592 & .524 & 0.0110 & $+0.5\%$ \\
KIVI & INT4 & 3.19$\times$ & 26.58 & .824 & .201 & .852 & .919 & .594 & .525 & 0.0109 & $-0.4\%$ \\
TurboQuant & K4/V4 & 3.82$\times$ & 22.49 & .724 & .269 & .852 & .918 & .594 & .524 & 0.0117 & $+7.0\%$ \\
\rowcolor{oursblue}
\textbf{SuBitKV} & $Q=4$ & \textbf{3.41$\times$} & \textbf{40.16} & \textbf{.907} & \textbf{.132} & .852 & .918 & .594 & .525 & 0.0109 & $-0.2\%$ \\
\rowcolor{oursblue}
\textbf{SuBitKV} & $Q=2$ & \textbf{5.94$\times$} & \textbf{31.07} & \textbf{.876} & \textbf{.161} & .852 & .918 & .593 & .525 & 0.0110 & $+0.8\%$ \\
\rowcolor{oursblue}
\textbf{SuBitKV} & $Q=1$ & \textbf{9.45$\times$} & \textbf{26.31} & \textbf{.799} & \textbf{.220} & .847 & .916 & .587 & .522 & 0.0113 & $+3.2\%$ \\
\cmidrule(lr){1-12}
QuantVideo & INT2 & 5.61$\times$ & 18.87 & .574 & .408 & .822 & .901 & .567 & .493 & 0.0205 & $+88.0\%$ \\
KIVI & INT2 & 5.32$\times$ & 20.13 & .650 & .341 & .849 & .915 & .576 & .509 & 0.0119 & $+8.9\%$ \\
TurboQuant & K2/V2 & 7.31$\times$ & 16.45 & .485 & .498 & .788 & .888 & .498 & .440 & 0.0258 & $+136.3\%$ \\
\rowcolor{oursviolet}
\textbf{SuBitKV} & $Q=0.5$ & \textbf{13.33$\times$} & \textbf{25.11} & \textbf{.759} & \textbf{.252} & .841 & .913 & .585 & .519 & 0.0134 & $+22.7\%$ \\
\rowcolor{oursviolet}
\textbf{SuBitKV} & $Q=0.2$ & \textbf{18.20$\times$} & \textbf{22.93} & \textbf{.698} & \textbf{.305} & .832 & .908 & .582 & .516 & 0.0155 & $+42.1\%$ \\
\rowcolor{oursviolet}
\textbf{SuBitKV} & $Q=0$ & \textbf{24.02$\times$} & \textbf{21.43} & \textbf{.655} & \textbf{.341} & .827 & .906 & .580 & .520 & 0.0185 & $+69.4\%$ \\

\bottomrule
\end{tabular*}
}
\vspace{-6pt}
\end{table}

\noindent\textbf{Sub-bit storage with improved reference fidelity.}
On Wan2.2, Q=0.2 reaches $21.42\times$ compression, or 0.747 effective bits
per KV element ($b_{\mathrm{eff}}=16/R$).
Compared with KIVI INT2, it uses a $4.02\times$ smaller cache and reduces
LPIPS from 0.388 to 0.327 (15.7\%).
VBench remains close to BF16 on Wan2.2 and HY-WorldPlay
(Table~\ref{tab:main_results}).
At Q=0.5 on Wan2.2, SuBitKV reaches $14.98\times$ compression with 0.276 LPIPS,
versus $4.77\times$ and 0.473 for QuantVideo INT2: a $3.14\times$ smaller
cache with 41.6\% lower LPIPS. Even at Q=0, Wan2.2 reaches $30.09\times$
compression with 0.416 LPIPS, still 12.1\% lower than QuantVideo INT2.

\noindent\textbf{Higher fidelity across backbones.}
On Wan2.2, Q=2 gives $6.14\times$ compression with 0.191 LPIPS, using a
$1.92\times$ smaller cache than KIVI INT4 while lowering LPIPS by 26.8\%.
On HY-WorldPlay, Q=2 yields 31.07~dB/0.161 at $5.94\times$ compression,
versus approximately 26.5~dB/0.201 for 4-bit QuantVideo and KIVI at about
$3.2\times$. Self-Forcing shows the same trend
(Appendix~\ref{sec:appendix_selfforcing}).

\noindent\textbf{Delayed post-boundary discontinuity.}
At Q=1, SuBitKV lowers next-pair TWE relative to QuantVideo INT2 by 15.3\%
on Wan2.2 and 45.1\% on HY-WorldPlay. Self-Forcing shows the same trend,
with slightly lower TWE than KIVI INT2; at Q=0, SuBitKV has higher TWE than QuantVideo
INT2 on Wan2.2 and Self-Forcing, but lower TWE on HY-WorldPlay (Appendix~\ref{sec:appendix_selfforcing}).

\noindent\textbf{Cross-metric trade-offs.}
At Q=0.2 on HY-WorldPlay, SuBitKV uses $3.42\times$ smaller cache footprints
than KIVI INT2 and improves LPIPS from 0.341 to 0.305, while subject consistency
decreases from 0.849 to 0.832 and next-pair TWE increases by 30.5\%
(0.011899 to 0.015526).

\subsection{Representation Ablations}
\label{sec:ablation}

\begin{figure}[!t]
    \vspace{-4pt}
    \centering
    \includegraphics[width=\textwidth,trim=0bp 13bp 0bp 6bp,clip]{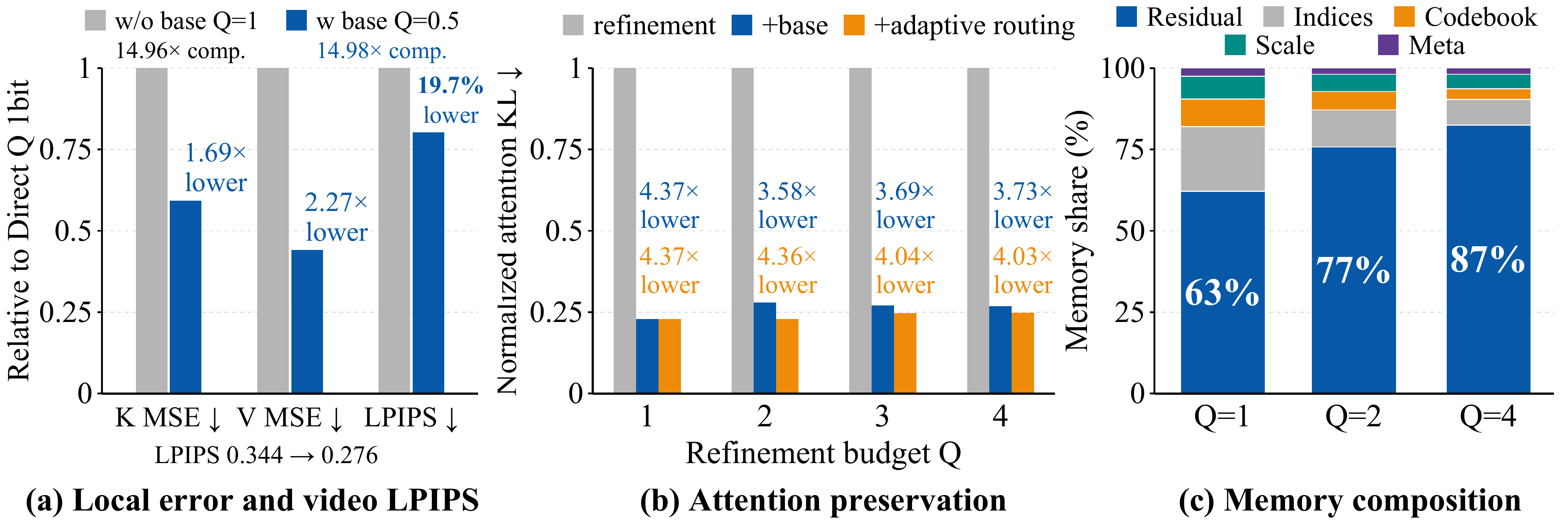}
    \vspace{-15pt}
    \caption{\textbf{Representation quality and storage.}
    (a) K/V MSE and video LPIPS with ($Q=0.5$) and without ($Q=1$) the
    persistent base, normalized to the latter. LPIPS uses default temporal scheduling.
    (b) Attention KL relative to BF16, normalized to refinement-only at each $Q$.
    Refinement denotes direct quantization; +base adds the persistent base;
    +adaptive routing adds fixed, offline-calibrated layer--head precision allocation.
    (c) Memory composition at $Q=1,2,4$.}
    \label{fig:representation_ablation}
    \vspace{-10pt}
\end{figure}

\noindent\textbf{Persistent base.}
At nearly matched storage, Figure~\ref{fig:representation_ablation}(a) shows
that adding the persistent base lowers LPIPS from 0.344 to 0.276 (19.7\%) and
reduces K/V reconstruction MSE by $1.69\times$/$2.27\times$ relative to
refinement-only quantization ($14.98\times$ versus $14.96\times$ compression).
These gains at comparable cache sizes indicate that the joint base--refinement
representation uses the available bits more effectively than refinement alone.

\par\noindent\begin{minipage}{\textwidth}
\makeatletter\def\@captype{table}\makeatother
\noindent\begin{minipage}[t]{0.50\textwidth}
\vspace{0pt}
\noindent\textbf{Hadamard conditioning for keys.}
Table~\ref{tab:hadamard} evaluates Hadamard mixing on the base residual. For K residuals,
the transform reduces the channel-energy coefficient of variation by 89.2\%
and kurtosis by 88.9\%; logit and attention-output MSE decrease by 70.0\% and
94.5\%. V residuals are already more isotropic, supporting the lighter direct
path for V.
\end{minipage}\hfill
\begin{minipage}[t]{0.46\textwidth}
\makeatletter\def\@captype{table}\makeatother
\vspace{0pt}
\vspace{-\abovecaptionskip}
\centering
\setlength{\tabcolsep}{1.8pt}
\renewcommand{\arraystretch}{1.00}

\caption{\textbf{Effect of Hadamard mixing.}}
\label{tab:hadamard}
\par\vspace{2pt}

\fontsize{8}{9}\selectfont
\begin{tabular*}{\linewidth}{@{\extracolsep{\fill}}lrrr@{}}
\toprule
Metric & w/o H. & w H. & $\Delta$ \\
\midrule
K energy CV
& .2551 & .0276 & $-89.2\%$ \\

K kurtosis
& 9.274 & 1.030 & $-88.9\%$ \\

V energy CV
& .0156 & .0143 & $-8.1\%$ \\

\midrule
Logit MSE
& $1.50{\times}10^{-2}$
& $4.50{\times}10^{-3}$
& $-70.0\%$ \\

Output MSE
& $1.39{\times}10^{-4}$
& $7.61{\times}10^{-6}$
& $-94.5\%$ \\
\bottomrule
\end{tabular*}

\end{minipage}

\end{minipage}\par

\noindent\textbf{Attention preservation and sensitivity allocation.}
The persistent base lowers attention KL by $3.58$--$4.37\times$
relative to direct quantization (Figure~\ref{fig:representation_ablation}(b)).
At 2 bits, layer--head routing further reduces KL by approximately 17.9\% relative to the same base--refinement representation without routing
, reaching a $4.36\times$ total reduction.
This diagnostic fixes average residual precision,
with additional storage for the persistent base; panel (a) provides the comparison
at nearly matched total storage.

\subsection{Time-Adaptive Precision Allocation}
\label{sec:adaptive_ablation}

\begin{figure}[!t]
    \centering
    {\setlength{\unitlength}{1bp}%
    \resizebox{\textwidth}{!}{%
    \begin{picture}(396,124.5)
        \put(0,0){\includegraphics[width=396bp,trim=0bp 0bp 0bp 2bp,clip]{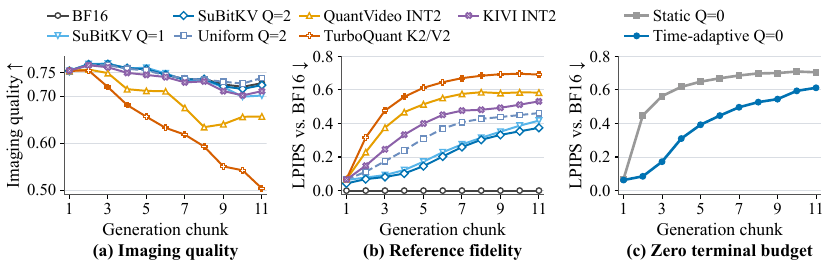}}
        \put(258,0){\color{white}\rule{138bp}{13bp}}
        \put(394,3.4375){\makebox[0pt][r]{\normalfont\bfseries\fontsize{8.5bp}{10bp}\selectfont (c) Zero terminal refinement budget}}
    \end{picture}}}
    \vspace{-15pt}
    \caption{\textbf{Quality over generation on Wan2.2.}
    (a) Imaging Quality; (b) per-chunk LPIPS; (c) static $Q=0$ uses no residual
    refinements throughout generation, while time-adaptive $Q=0$ retains
    temporary refinements before removing them all at the final admission.
    LPIPS in (b,c) is evaluated
    independently per chunk. Uniform and time-adaptive Q=2 share the same
    nominal peak KV capacity.}
    \label{fig:temporal_quality}
    \vspace{-10pt}
\end{figure}

Uniform Q=2 outperforms the compression baselines in per-chunk LPIPS, and
time-adaptive Q=2 improves it further at the same nominal peak KV capacity
(Figure~\ref{fig:temporal_quality}(b)). Scheduled Q=1 and Q=2 retain Imaging
Quality close to BF16 (Figure~\ref{fig:temporal_quality}(a)).

\noindent\textbf{Zero terminal residual budget.}
Figure~\ref{fig:temporal_quality}(c) compares static and time-adaptive Q=0,
both ending with zero residual payload. Time-adaptive precision uses otherwise idle
cache capacity for temporary refinements and lowers independently evaluated
per-chunk LPIPS, including on the final chunk.
Early cache reads condition subsequent chunks, which in turn produce new keys
and values. Earlier precision can therefore affect states later retained in a
base-only cache; each run retains its own generated history. LPIPS rises
with generation length in both settings, with lower deviation from BF16 under
adaptive precision.

\subsection{Efficiency Evaluation}
\label{sec:efficiency}

\noindent\textbf{Memory footprint and cache capacity.}
Figure~\ref{fig:representation_ablation}(c) breaks down cache storage across
refinement budgets. Lower budgets reclaim refinement storage while preserving
the persistent bases; at $Q=0$, the terminal refinement payload is fully removed.

\noindent\textbf{Offline calibration cost.}
Offline calibration uses 20 videos per backbone to fit shared codebooks and
routing profiles, taking approximately 62 minutes on Wan2.2 and 140 minutes on
HY-WorldPlay, mostly for generation and KV-cache saving. This one-time cost is
below 30 times the corresponding single-video end-to-end latency; fitted
parameters are reused across held-out generations.

\par\noindent\begin{minipage}{\textwidth}
\makeatletter\def\@captype{table}\makeatother
\noindent\begin{minipage}[t]{0.50\textwidth}
\vspace{0pt}
\noindent\textbf{End-to-end latency.}
Table~\ref{tab:e2e_runtime} reports mean Wan2.2 runtime.
SuBitKV adds 0.44--3.37\% end-to-end overhead relative to BF16
in these measurements. Encoding takes 1.26--1.59\,s, while decoding
increases from 2.00\,s at $Q=0$ to 5.13\,s at $Q=4$ as more
residual detail is retained. These codec costs keep the runtime impact small across the reported
budgets. Calibration and dynamic programming remain offline.
\end{minipage}\hfill
\begin{minipage}[t]{0.46\textwidth}
\makeatletter\def\@captype{table}\makeatother
\vspace{0pt}
\centering
\vspace{-\abovecaptionskip}
\caption{Wan2.2 runtime (s) and overhead over BF16. Enc./Dec.: encoding/decoding.}
\label{tab:e2e_runtime}
\par\vspace{\baselineskip}
\fontsize{8}{9}\selectfont
\setlength{\tabcolsep}{2.2pt}
\renewcommand{\arraystretch}{1.00}
\begin{tabular*}{\linewidth}{@{\extracolsep{\fill}}lrrc@{}}
    \toprule
    Config. & E2E & Overhead & Enc. / Dec. \\
    \midrule
    BF16    & 255.85 & ---     & ---         \\
    $Q=0$   & 258.20 & +0.92\% & 1.26 / 2.00 \\
    $Q=0.2$ & 261.03 & +2.02\% & 1.50 / 2.56 \\
    $Q=0.5$ & 263.76 & +3.09\% & 1.48 / 3.38 \\
    $Q=1$   & 257.71 & +0.73\% & 1.44 / 4.01 \\
    $Q=2$   & 256.99 & +0.44\% & 1.51 / 4.32 \\
    $Q=4$   & 264.49 & +3.37\% & 1.59 / 5.13 \\
    \bottomrule
\end{tabular*}
\end{minipage}
\end{minipage}\par

\section{Conclusion}
\label{sec:conclusion}

In this work, we introduce SuBitKV, a training-free sub-bit KV cache
compression framework for autoregressive video generation.
It uses residual vector quantization to maintain a low-memory
approximation of the full KV cache.
Our time-adaptive strategy further uses available memory to improve
cache fidelity without increasing peak memory usage.
Extensive experiments across three video-generation and world-model
backbones demonstrate a strong memory--quality trade-off.
On Wan2.2, SuBitKV achieves $21.42\times$ compression with near-BF16
VBench scores and reaches $30.09\times$ under tighter memory budgets.
Together, these results demonstrate that sub-bit KV compression can make
full-history autoregressive video generation practical under limited GPU memory.

\clearpage
\section*{Reproducibility Statement}
Section~\ref{sec:exp_setup} and Appendix~\ref{sec:appendix_protocol} report
generation settings, evaluation protocols, hardware, and cache-memory accounting.
Section~\ref{sec:method} and Appendix~\ref{app:algorithm} describe the codec,
calibration, and precision-schedule construction.
Appendix~\ref{sec:bmae_protocol} specifies the temporal-error evaluation.

\section*{AI Use Statement}
Generative AI tools were used to assist with manuscript drafting and editing,
figure and table presentation, and feedback on research methodology,
experimental design, and interpretation of results. The authors reviewed all
AI-assisted work and take responsibility for the final content, claims, and
artifacts in this submission.

\bibliography{references}
\bibliographystyle{plainnat}

\appendix
\section{Appendix}
\label{sec:appendix}

\subsection{Method Configuration and Precision Schedule}
\label{app:algorithm}
\label{app:frozen_schedule}

\begin{figure}[!htbp]
    \centering
    \includegraphics[width=0.96\linewidth]{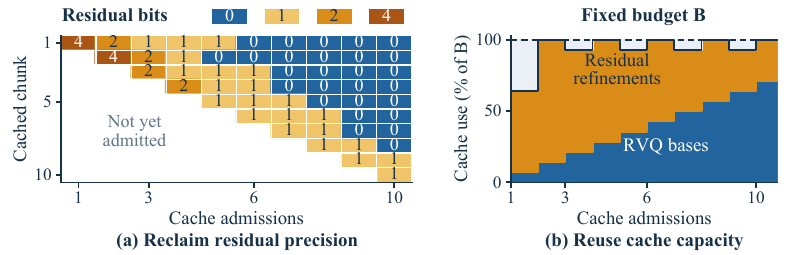}
    \caption{\textbf{Wan2.2 $Q=0.2$ precision schedule (Section~\ref{sec:method_scheduler}).}
    (a) White cells indicate unadmitted chunks; zero bits retain the persistent base only.
    The first chunk follows $4\!\rightarrow\!2\!\rightarrow\!1\!\rightarrow\!0$;
    the final two retain one-bit refinements. In contrast, $Q=0$ ends with
    no residuals. (b) Illustrative resident-cache allocation with equal-sized bases.}
    \label{fig:scheduling_behavior}
\end{figure}

Table~\ref{tab:appendix_method} supplements Sections~\ref{sec:method_rvq}--\ref{sec:method_scheduler};
Figure~\ref{fig:scheduling_behavior} shows the stored schedule used online.

\begin{table}[!htbp]
\centering
\caption{\textbf{Method configuration.} Settings are frozen before held-out generation.}
\label{tab:appendix_method}
{\normalsize
\renewcommand{\arraystretch}{1.13}
\begin{tabular}{@{}>{\raggedright\arraybackslash}p{0.20\linewidth}>{\raggedright\arraybackslash}p{0.76\linewidth}@{}}
\toprule
Component & Setting \\
\midrule
Encoding unit & One complete per-head K/V vector; no channel partitioning. Dictionaries are separate for each layer, head, and tensor type. \\
Persistent base (\S\ref{sec:method_rvq}) & 64 prototypes per RVQ stage, stored in INT4; 4--16 stages. Stop after two consecutive relative MSE reductions below $\tau$ in Eq.~\eqref{eq:rvq_stopping_threshold}, with $\lambda=1$. Depth and indices then remain fixed. \\
K refinement (\S\ref{sec:method_residual}) & Frame-wise spatial centering and full-vector signed Hadamard mixing, followed by truncatable residual refinement. The decoder reverses the transform and restores the stored mean. \\
V refinement (\S\ref{sec:method_residual}) & Truncatable refinement in the original residual coordinates. Positive-rate truncation reuses the stored scale; no historical residual is re-encoded. \\
Precision states & $b=16$: BF16 KV; $b\in\{8,4,3,2,1\}$: persistent base plus residual codes and local metadata; $b=0$: base only, with residual codes, scales, and K means removed. \\
Calibration & 20 videos per backbone. BF16 replay supplies age-dependent attention-mass weights; K records attention KL and output normalized MSE, and V records output normalized MSE. \\
Allocation (\S\ref{sec:method_scheduler}) & DP uses calibrated importance and distortion profiles to construct a schedule for the planning horizon and cache budget. The stored schedule is reused across prompts. \\
Cache lifecycle & Look up target precisions; truncate old prefixes; construct each incoming persistent base once and install the selected representation. Attention reads decode retained history; later truncations do not recompute the base or refit scales. \\
\bottomrule
\end{tabular}}
\end{table}

\subsubsection{Dynamic Programming for the Precision Schedule}
\label{app:allocation_procedure}

Algorithm~\ref{alg:refinement_allocation} constructs one schedule row at each
admission. For row $t$, it reserves $F(t)$ bytes for persistent bases, shared
storage, and workspace, leaving $C(t)=B-F(t)$ for refinements.
The candidate set $\mathcal{A}_i$ contains the precisions still available to
chunk $i$; the new chunk has access to all states in $\mathcal{S}$.

Let $V_i(c)$ be the minimum weighted distortion for the first $i$ chunks
using at most $c$ bytes of refinement storage. Initialize $V_0(c)=0$ for
$c\ge0$. The transition is
\begin{equation}
 V_i(c)=
 \min_{\substack{b\in\mathcal{A}_i\\M_i(b)\le c}}
 \left[V_{i-1}\!\left(c-M_i(b)\right)+w_i(t)D(b)\right].
 \label{eq:allocation_dp}
\end{equation}
An empty candidate set gives $V_i(c)=+\infty$.
A row is feasible when $C(t)\ge0$ and $V_t(C(t))$ is finite.
Backtracking from this state recovers the selected precisions
$\mathbf{b}(t)$, which become the upper bounds for existing chunks in
the next row. The importance and distortion profiles are calibrated once
and remain fixed during schedule construction.

Online generation reads the stored row and truncates old refinements before
installing the incoming representation. Each incoming base is constructed once;
later precision reductions shorten the residual prefixes while retaining the base.
The workspace reservation covers cache construction and attention-time decoding.
Cache and workspace bytes are checked against the execution budget $B$;
model weights and unrelated activations are outside this budget.

\subsection{Evaluation Settings and Memory Accounting}
\label{sec:appendix_protocol}
\label{sec:appendix_baselines}

\paragraph{Clarification on experimental settings.}
We use the Wan2.2-5B (WorldPlay AR-distilled) checkpoint, with causal attention
across chunks and persistent historical KV, rather than the bidirectional
attention of vanilla Wan2.2-5B. SuBitKV compresses the historical KV using
offline codec calibration, with no additional generator fine-tuning.
Throughout the paper, Wan2.2 and Wan2.2-5B refer to this WorldPlay
AR-distilled checkpoint. Table~\ref{tab:checkpoint_settings} specifies the
two Wan-based checkpoints and generation layouts;
Table~\ref{tab:appendix_protocol} supplements the measurement scopes in
Section~\ref{sec:exp_setup}.

\begin{table}[!htbp]
\centering
\caption{\textbf{Checkpoint and generation settings for the two Wan-based models.}
Latent layouts count chunks and latent frames per chunk.}
\label{tab:checkpoint_settings}
{\small
\renewcommand{\arraystretch}{1.13}
\begin{tabular}{@{}>{\raggedright\arraybackslash}p{0.19\linewidth}>{\raggedright\arraybackslash}p{0.36\linewidth}>{\raggedright\arraybackslash}p{0.36\linewidth}@{}}
\toprule
Setting & Wan2.2-5B (WorldPlay AR-distilled) & Self-Forcing 1.3B \\
\midrule
Base & Wan2.2-TI2V-5B & Wan2.1-T2V-1.3B \\
Post-trained checkpoint & WorldPlay \path{wan_distilled_model/model.pt} & Self-Forcing \path{self_forcing_dmd.pt}, EMA weights \\
Attention / generation & Causal across chunks; persistent historical KV & Causal across chunks; persistent historical KV \\
Latent layout & $11$ chunks $\times\,4$ frames $=44$ & $10$ chunks $\times\,3$ frames $=30$ \\
RGB output & 173 frames, $1280\times704$ & 117 frames, $832\times480$ \\
Denoising & Four-step distilled sampler; guidance scale 1 & Four-step DMD sampler \\
\bottomrule
\end{tabular}}
\end{table}

\begin{table}[!htbp]
\centering
\caption{\textbf{Evaluation settings and measurement scopes.}}
\label{tab:appendix_protocol}
{\normalsize
\renewcommand{\arraystretch}{1.13}
\begin{tabular}{@{}>{\raggedright\arraybackslash}p{0.20\linewidth}>{\raggedright\arraybackslash}p{0.76\linewidth}@{}}
\toprule
Item & Protocol \\
\midrule
Wan2.2-5B & $1280\times704$, 16 fps; 11 chunks / 173 decoded frames; four denoising steps, guidance scale 1. \\
Self-Forcing & $832\times480$; 10 chunks / 30 latent frames / 117 decoded frames; four-step DMD sampler with EMA weights. \\
HY-WorldPlay-8B & Image, text, and camera-action conditioning; 12 chunks for main quality evaluation, 10 chunks for temporal evaluation; $832\times480$. \\
Held-out split & 973 MovieGenVideoBench samples, excluding 20 calibration prompts and 10 earlier-experiment prompts from 1003. HY uses each source video's first frame as the image condition. \\
Reconstruction & Same-seed BF16 references; uncompressed prefixes excluded. Self-Forcing VBench coverage is specified in Table~\ref{tab:selfforcing_results}. \\
Common baseline policy & Same prompts, seeds, settings, attention-visible history, and retention policy. Each admitted chunk is encoded once and decoded on later reads; no extra persistent high-precision history window. \\
Compression interface & Before positional encoding; decoded KV enters the original attention interface. \\
Precision units & $b_i(t)$: chunk $i$'s retained precision; $Q$: target residual-budget parameter; $b_{\mathrm{eff}}=16/R$: effective physical rate at measured compression ratio $R$. \\
Hardware & A100 GPUs for large-scale runs; RTX 6000 Ada GPUs for system profiling. \\
\bottomrule
\end{tabular}}
\end{table}

\paragraph{Cache-memory scope.}
\label{sec:appendix_memory_accounting}
Using the storage terms in Algorithm~\ref{alg:refinement_allocation},
\begin{equation}
\begin{aligned}
M_{\mathrm{persistent}}(t)
 &=M_{\mathrm{shared}}+M_{\mathrm{metadata}}
   +\sum_{i=1}^{t}\!\left[M_{\mathrm{base},i}(t)+M_{\mathrm{ref},i}(b_i(t))\right],\\
M_{\mathrm{cache,peak}}
 &=\max_t\left[M_{\mathrm{persistent}}(t)+M_{\mathrm{workspace}}(t)\right].
\end{aligned}
\label{eq:protocol_persistent_memory}
\end{equation}
Shared codebooks and frozen codec parameters are counted once; local
refinement includes its required scales and means, with $M_{\mathrm{ref},i}(0)=0$.
All terms use physical stored bytes. Cache-related workspace is included;
model weights and unrelated activations are not.

\label{sec:appendix_chunk_decode}
Historical chunks decode directly into the current layer's preallocated
K/V buffers, reusing chunk-local scratch rather than a second concatenated
history copy.

\subsection{Delayed Post-Boundary Discontinuity Protocol}
\label{sec:bmae_protocol}
\label{sec:temporal_mechanism}

Table~\ref{tab:appendix_twe} specifies the targeted temporal metric in
Section~\ref{sec:bmae}, also reported in Tables~\ref{tab:main_results}
and~\ref{tab:selfforcing_results}.

\begin{table}[!htbp]
\centering
\caption{\textbf{Delayed post-boundary discontinuity evaluation.} The offset is identical across methods.}
\label{tab:appendix_twe}
{\normalsize
\renewcommand{\arraystretch}{1.13}
\begin{tabular}{@{}>{\raggedright\arraybackslash}p{0.20\linewidth}>{\raggedright\arraybackslash}p{0.76\linewidth}@{}}
\toprule
Step & Setting \\
\midrule
Subset & The same held-out videos per setting for temporal and quality evaluation. Prompts, seeds, and chunk boundaries match across methods within each backbone. \\
Frame selection & If chunk $k$ ends at $e_k$, score exactly the first adjacent-frame pair inside the next chunk, $(e_k+1,e_k+2)$, when both frames exist, excluding the first chunk; no offset search or window maximization. \\
Optical flow & Resize RGB to $640\times352$; torchvision RAFT-small with official default weights and preprocessing~\citep{teed2020raft}. Estimate forward flow $F$ and backward flow $B$. \\
Alignment and mask & Backward-warp $I_t$ and $F$ into frame $t+1$ coordinates using $B$, yielding $\widehat I_t$ and $\widehat F$. Mask $M_t$ retains in-bounds pixels satisfying $\|B+\widehat F\|_2^2\le0.01(\|B\|_2^2+\|\widehat F\|_2^2)+0.5$~\citep{meister2018unflow}. \\
Signal & Luminance $Y=0.2126R+0.7152G+0.0722B$; exclude empty-mask pairs rather than assign zero. \\
Aggregation & Average valid selected pairs within each video, then equally across videos. Report TWE and its percentage change from BF16; lower is better. \\
\bottomrule
\end{tabular}}
\end{table}

\begin{equation}
\operatorname{TWE}_{i,t}^{m}
 =\frac{\sum_x M_t(x)\,
 |Y(I_{t+1})(x)-Y(\widehat I_t)(x)|}
 {\sum_x M_t(x)}.
\label{eq:twe}
\end{equation}
This fixed offset targets the observed second-frame appearance jump.
TWE is reported alongside reconstruction and VBench scores.

\subsection{Additional Backbone Results}
\label{sec:appendix_selfforcing}

Table~\ref{tab:selfforcing_results} extends the main comparison
(Section~\ref{sec:main_results}) to Self-Forcing.

\begin{table}[!htbp]
\centering
\caption{\textbf{Self-Forcing results.}
Metrics and notation follow Table~\ref{tab:main_results}; reconstruction and
VBench use the same held-out prompts for all methods and configurations.
TWE evaluates the first adjacent-frame pair inside the next chunk, i.e.\ $(e+1,e+2)$, excluding the first chunk; lower is better.}
    \label{tab:selfforcing_results}
{\normalsize
\setlength{\tabcolsep}{0.4pt}
\renewcommand{\arraystretch}{1.12}
\begin{tabular*}{\textwidth}{@{\extracolsep{\fill}}lccccccccccc@{}}
\toprule
& & & \multicolumn{3}{c}{Reconstruction} & \multicolumn{4}{c}{VBench} & \multicolumn{2}{c}{Temporal} \\
\cmidrule(lr){4-6}\cmidrule(lr){7-10}\cmidrule(lr){11-12}
\textbf{Method}
& Config.
& Comp. $\uparrow$
& PSNR $\uparrow$
& SSIM $\uparrow$
& LPIPS $\downarrow$
& Subj. $\uparrow$
& Bkg. $\uparrow$
& Img. $\uparrow$
& Aes. $\uparrow$
& TWE $\downarrow$
& \shortstack{Change\\(\%) $\downarrow$} \\
\midrule
BF16 & BF16 & 1.00$\times$ & -- & -- & -- & .940 & .944 & .701 & .603 & 0.0127 & $0.0\%$ \\
QuantVideo & INT4 & 3.16$\times$ & 25.02 & .816 & .102 & .940 & .944 & .701 & .603 & 0.0127 & $-0.2\%$ \\
KIVI & INT4 & 3.19$\times$ & 25.32 & .823 & .099 & .940 & .944 & .701 & .603 & 0.0128 & $+0.4\%$ \\
TurboQuant & K4/V4 & 3.82$\times$ & 19.31 & .659 & .203 & .939 & .943 & .696 & .600 & 0.0131 & $+2.9\%$ \\
\rowcolor{oursblue}
\textbf{SuBitKV} & $Q=4$ & \textbf{3.37$\times$} & \textbf{33.40} & \textbf{.916} & \textbf{.044} & .940 & .944 & .701 & .603 & 0.0127 & $+0.2\%$ \\
\rowcolor{oursblue}
\textbf{SuBitKV} & $Q=2$ & \textbf{5.83$\times$} & \textbf{30.27} & \textbf{.888} & \textbf{.060} & .940 & .944 & .701 & .603 & 0.0127 & $-0.0\%$ \\
\rowcolor{oursblue}
\textbf{SuBitKV} & $Q=1$ & \textbf{9.18$\times$} & \textbf{26.32} & \textbf{.831} & \textbf{.093} & .939 & .944 & .701 & .603 & 0.0127 & $-0.0\%$ \\
\midrule
QuantVideo & INT2 & 5.22$\times$ & 17.95 & .605 & .251 & .933 & .941 & .699 & .597 & 0.0138 & $+9.0\%$ \\
KIVI & INT2 & 5.32$\times$ & 19.09 & .662 & .195 & .942 & .945 & .700 & .602 & 0.0127 & $+0.2\%$ \\
TurboQuant & K2/V2 & 7.31$\times$ & 15.97 & .502 & .463 & .846 & .903 & .588 & .524 & 0.0154 & $+21.2\%$ \\
\rowcolor{oursviolet}
\textbf{SuBitKV} & $Q=0.5$ & \textbf{13.20$\times$} & \textbf{25.28} & \textbf{.802} & \textbf{.114} & .936 & .943 & .699 & .602 & 0.0134 & $+5.2\%$ \\
\rowcolor{oursviolet}
\textbf{SuBitKV} & $Q=0.2$ & \textbf{17.95$\times$} & \textbf{22.79} & \textbf{.741} & \textbf{.161} & .932 & .941 & .698 & .601 & 0.0138 & $+8.3\%$ \\
\rowcolor{oursviolet}
\textbf{SuBitKV} & $Q=0$ & \textbf{23.53$\times$} & \textbf{19.70} & \textbf{.637} & \textbf{.255} & .915 & .932 & .696 & .595 & 0.0161 & $+26.5\%$ \\
\bottomrule
\end{tabular*}
}
\end{table}

\clearpage
\raggedbottom
\subsection{Persistent-Base Depth and Calibration}
\label{sec:appendix_depth}
\label{sec:appendix_calibration_size}
\label{sec:appendix_rvq_offline}

These controlled Wan2.2 diagnostics examine base reconstruction,
conditioning, and temporal importance on the stated held-out subsets,
separately from the 973-sample comparison in Table~\ref{tab:main_results}.

\begin{figure}[H]
\centering
\includegraphics[width=\linewidth]{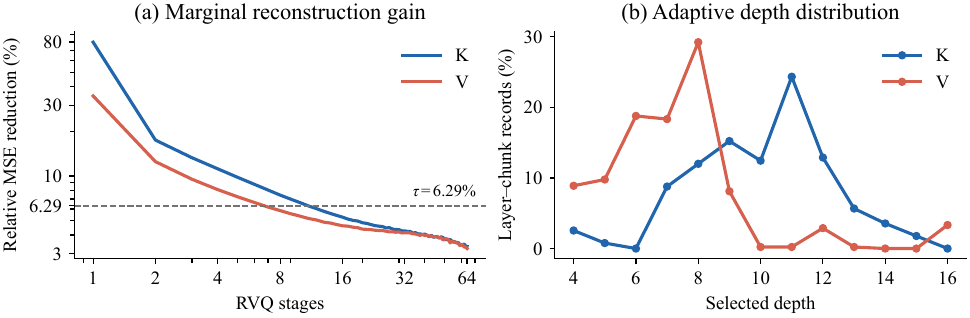}
\caption{\textbf{Stage gains and selected depths.} Left: marginal MSE
reduction from a 64-stage sweep, aggregated over 720 held-out layer--head
units. Right: selected depths in a separate adaptive-depth replay of
10 prompts, 30 layers, and chunks 0, 4, and 9 (900 records per tensor).
The dashed line is the rate--distortion reference used by the stopping rule.}
\label{fig:appendix_depth}
\end{figure}

\paragraph{Diminishing stage gains.}
Figure~\ref{fig:appendix_depth}(a) reports relative reductions in aggregate
mean MSE over 720 layer--head units. The first stage removes 79.78\% of
key MSE and 34.65\% of value MSE; at stage 64, marginal gains fall to
3.35\% and 3.24\%. With 64 prototypes, 128 channels, and $\lambda=1$,
the reference threshold is $\tau\simeq6.29\%$. The aggregate curves first
cross it at stages 11 and 7. These crossings illustrate diminishing
returns; selected depths follow the per-chunk, two-consecutive-stage rule.

\paragraph{Depth stability.}
The adaptive replay selects mean depths of 10.05 for K and 7.28 for V.
At a fixed layer and chunk, the across-prompt standard deviation averages
0.40 and 0.23 stages, and the mean range is 1.01 and 0.58 stages,
respectively. No range exceeds two stages. This supports adapting depth
to residual structure without establishing that the threshold is optimal
for every backbone.

\begin{figure}[H]
\centering
\begin{minipage}[t]{0.47\linewidth}
\vspace{0pt}
\includegraphics[width=\linewidth,trim=0bp 0bp 0bp 10.5bp,clip]{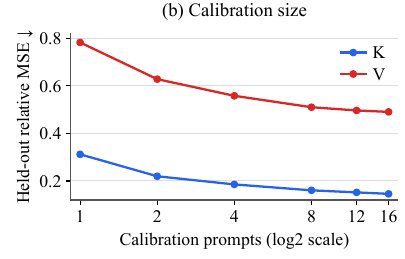}
\caption{\textbf{Calibration-size sensitivity.} Held-out relative
reconstruction error with the evaluation setting fixed.}
\label{fig:calibration_scaling}
\end{minipage}\hfill
\begin{minipage}[t]{0.50\linewidth}
\vspace{0pt}
\captionof{table}{\textbf{Calibration diversity.} Fixed training-vector
count; video scores use 10 held-out BF16 references.}
\label{tab:appendix_calibration}
\centering
\setlength{\tabcolsep}{3pt}
\begin{tabular}{@{}lrr@{}}
\toprule
Metric & 20 & 100 \\
\midrule
K base MSE $\downarrow$ & 0.24440 & 0.24020 \\
V base MSE $\downarrow$ & 0.52106 & 0.51484 \\
PSNR $\uparrow$ & 22.8247 & 22.5428 \\
SSIM $\uparrow$ & 0.72950 & 0.72293 \\
LPIPS $\downarrow$ & 0.23105 & 0.23692 \\
\bottomrule
\end{tabular}
\end{minipage}
\end{figure}

\paragraph{Calibration diversity.}
Figure~\ref{fig:calibration_scaling} gives the existing calibration-size
sweep. Table~\ref{tab:appendix_calibration} separately increases source
prompts from 20 to 100 at a fixed budget of 50,000 training vectors per
layer and head. Evaluation uses the same 10 held-out prompts and frozen
time-adaptive $Q=1$ setting. Base MSE falls by 1.72\% for K
and 1.19\% for V, without better mean video scores. Paired video
$p$-values are 0.208/0.296/0.172 for PSNR/SSIM/LPIPS; the differences
are not statistically significant. This supports the practical 20-video
default, not its optimality.

\clearpage
\subsection{Residual Structure and Key Conditioning}
\label{sec:appendix_conditioning}

\paragraph{K/V dispersion across prompts.}
We compare 1,200 matched residual records (10 prompts, 30 layers, four
spans) from a fixed eight-stage, 64-prototype RVQ base with INT4 codebooks.
K has higher channel-energy CV than V in every record; the median paired
ratio is 10.96. This measures unevenness of channel-wise mean-square
energy, not an absolute K/V energy ratio.

\begin{figure}[H]
\centering
\includegraphics[width=\linewidth]{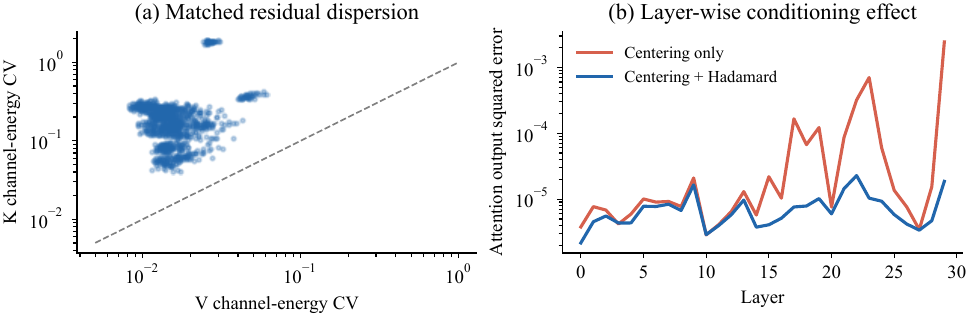}
\caption{\textbf{Residual dispersion and attention-output sensitivity.}
Left: matched raw-residual CV; the diagonal denotes equality. Right:
attention-output squared error, averaged over 10 prompts and 24 heads
per layer (7,200 units, standard RoPE). The panels use different
statistical units.}
\label{fig:appendix_conditioning}
\end{figure}

\paragraph{Layer-wise effect of Hadamard mixing.}
Holding spatial centering fixed, Hadamard mixing reduces mean output
error by 94.50\%, with lower means in 28 of 30 layers. Layer 29 supplies
58.6\% of the baseline error; excluding it still gives an 87.80\%
reduction. The effect is heterogeneous but extends beyond the last layer.
These attention-replay errors do not measure independent video-quality gains.

\begin{figure}[H]
\centering
\includegraphics[width=\linewidth]{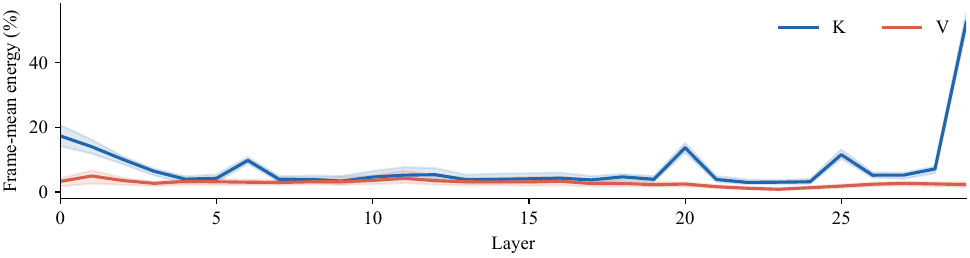}
\caption{\textbf{Frame-mean energy in base residuals.} Layer means over 10 held-out
prompts, with 10th--90th percentile bands across prompt means. V is a
structural comparison; the proposed value path does not subtract its mean.}
\label{fig:appendix_frame_mean}
\end{figure}

\paragraph{What spatial centering removes.}
For a frame with $n_f$ spatial tokens and residual mean
$\boldsymbol{\mu}_f$, we report the shared-mean energy fraction
$n_f\|\boldsymbol{\mu}_f\|_2^2/
\sum_j\|\mathbf{r}_{f,j}\|_2^2$.
In the corresponding fixed-base diagnostic, the mean fraction is
7.63\% for K and 2.79\% for V. Figure~\ref{fig:appendix_frame_mean}
shows its layer dependence. This shared component motivates separating
the key mean before mixing, without implying an independent LPIPS gain.

\clearpage
\subsection{History Age and Attention Importance}
\label{sec:appendix_age_utility}

We replay attention over 10 prompts, 30 layers, and nine history chunks
to examine the weights in Section~\ref{sec:method_scheduler}. Each
intervention compresses one K or V chunk; all other cache tensors stay
BF16. This diagnostic uses adaptive RVQ and frozen refinements.

\begin{figure}[H]
\centering
\includegraphics[width=\linewidth]{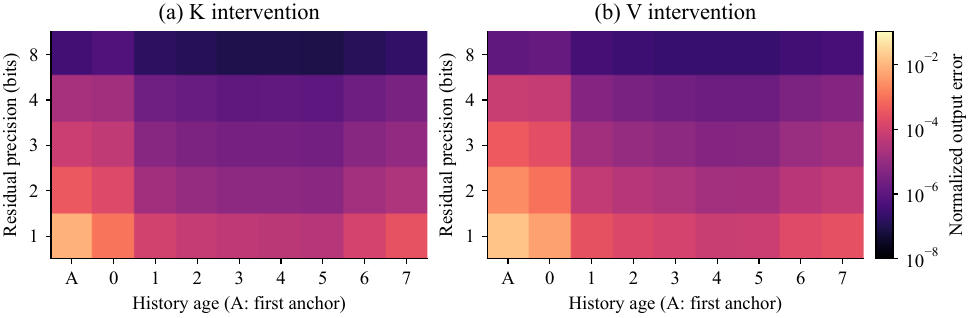}
\caption{\textbf{Precision and temporal importance in isolated interventions.}
Mean normalized output error under standard RoPE. Age increases from
recent to older chunks; A is the first anchor. Both panels use the same
log scale; the zero-error BF16 control is omitted.}
\label{fig:appendix_age_utility}
\end{figure}

Across ordinary ages, mean Spearman correlations of attention mass
with K KL/K output error/V output error are 0.941/0.877/0.892 for
standard RoPE and 0.928/0.843/0.898 for camera PRoPE, averaged over
prompt--layer units and five positive precisions (anchor excluded).
This supports importance-weighted distortion. The replay has no $b=0$
intervention and does not establish multi-chunk schedule optimality.

\subsection{RVQ Depth and Computational Cost}
\label{sec:appendix_depth_cost}

\begin{figure}[H]
\centering
\includegraphics[width=0.97\linewidth]{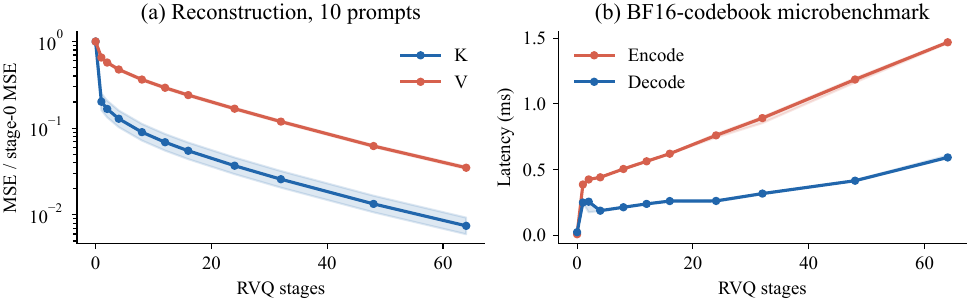}
\caption{\textbf{Reconstruction and depth-scaling cost.} Left: K/V normalized MSE with 95\%
paired-bootstrap intervals (720 units, 10,000 resamples). Right: median
encode/decode latency with interquartile bands; BF16-codebook microbenchmark.}
\label{fig:appendix_depth_cost}
\end{figure}

The sweep in Figure~\ref{fig:appendix_depth_cost} uses 720
layer--head units from 10 prompts, sampling 1,024 vectors per source
prompt/layer/head. Reconstruction error is mean MSE at depth $L$ divided
by mean MSE at depth zero.

The timing input is one K tensor of shape $[1,24,3520,128]$ from
prompt 0, layer 0, on RTX 6000 Ada: 10 warm-up and 100 timed iterations,
CUDA synchronization around each region, no file/codebook loading.
The timed RVQ operations use BF16 codebooks and scales.
These are depth-cost diagnostics, not separate K/V timings or production
end-to-end measurements.

\clearpage
\subsection{Additional Qualitative Video Comparisons}
\label{sec:appendix_qualitative}

We select five examples from the 10-prompt gallery: cycling (06), window
light (09), a dog in a residential street (08), a lakeside cabin (02),
and ice skating (03). All use the WorldPlay AR-distilled Wan2.2-5B checkpoint,
seed 42, four denoising steps, and 173 frames at $1280\times704$. Prompts 06 and 08 use
QuantVideo post-boundary TWE peaks separated by at least 48 frames;
prompts 09, 02, and 03 use fixed pairs. Indices match across methods. Heatmaps
share $[0,0.10]$; white pixels are invalid. Curves retain all 172 pairs
under Section~\ref{sec:bmae_protocol}'s definition. These selected
illustrations supplement aggregate scores; $Q=0.2$ is the residual budget.

\begin{figure}[H]
\centering
\includegraphics[width=0.96\linewidth]{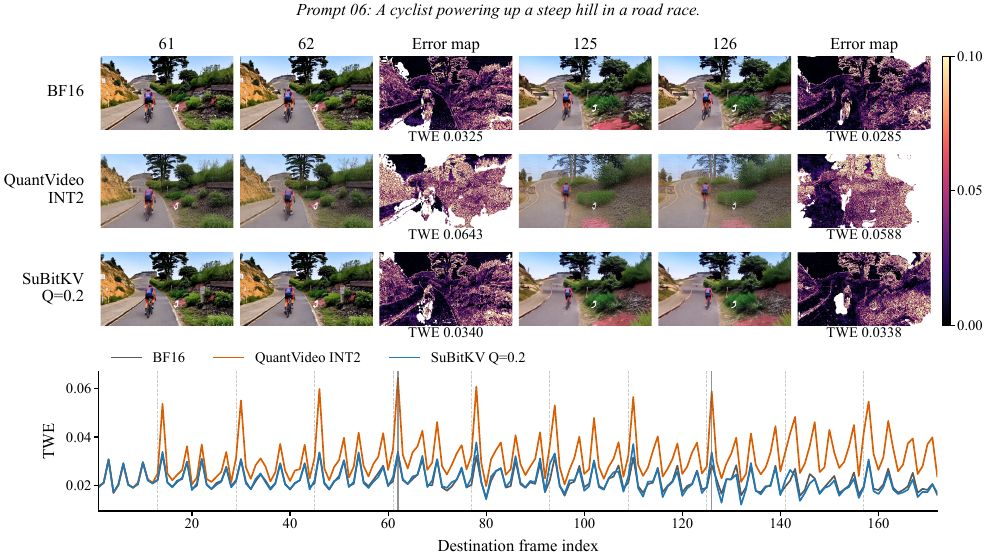}
\par\vspace{5pt}
\includegraphics[width=0.96\linewidth]{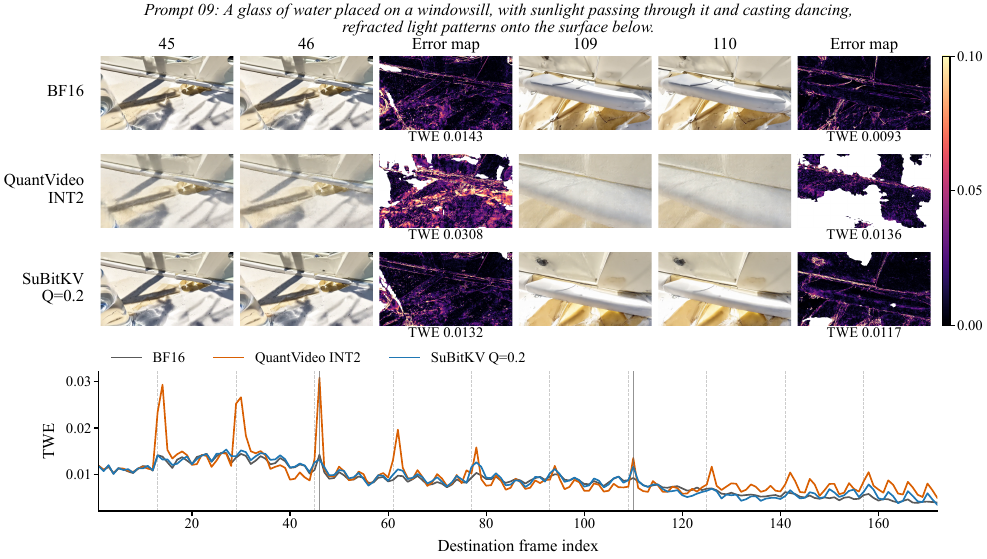}
\caption{\textbf{Cycling and window-light comparisons.} Prompt 06 uses
$61\!\to\!62$ and $125\!\to\!126$; prompt 09 uses
$45\!\to\!46$ and $109\!\to\!110$. Rows show
BF16, QuantVideo INT2, and SuBitKV $Q=0.2$. Each group shows two frames
and their motion-aligned error map. Dashed curve markers denote chunk
boundaries; solid markers denote the displayed destination frames. All
frame indices are zero-based.}
\label{fig:appendix_qualitative_01}
\end{figure}

\clearpage
\begin{figure}[H]
\centering
\includegraphics[width=\linewidth]{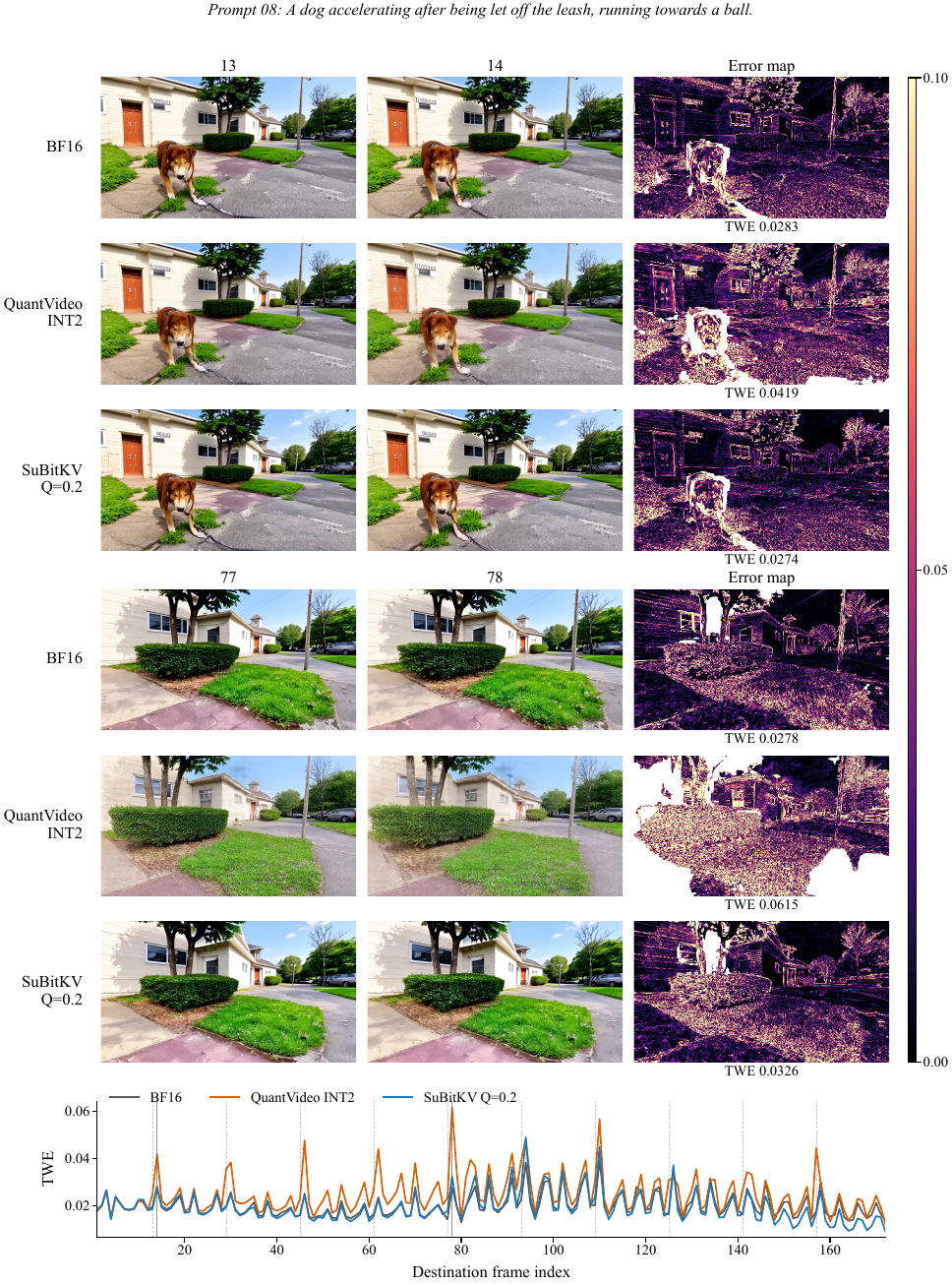}
\caption{\textbf{Dog and residential-street comparison (prompt 08).}
The upper block shows $13\!\to\!14$, and the lower block shows
$77\!\to\!78$. Each block orders BF16, QuantVideo INT2, and SuBitKV
$Q=0.2$ from top to bottom, with frames and the motion-aligned error map
from left to right. The shared color scale and full TWE curves use the
same definitions as Figure~\ref{fig:appendix_qualitative_01}.}
\label{fig:appendix_qualitative_23}
\end{figure}

\clearpage
\begin{figure}[H]
\centering
\includegraphics[width=0.96\linewidth]{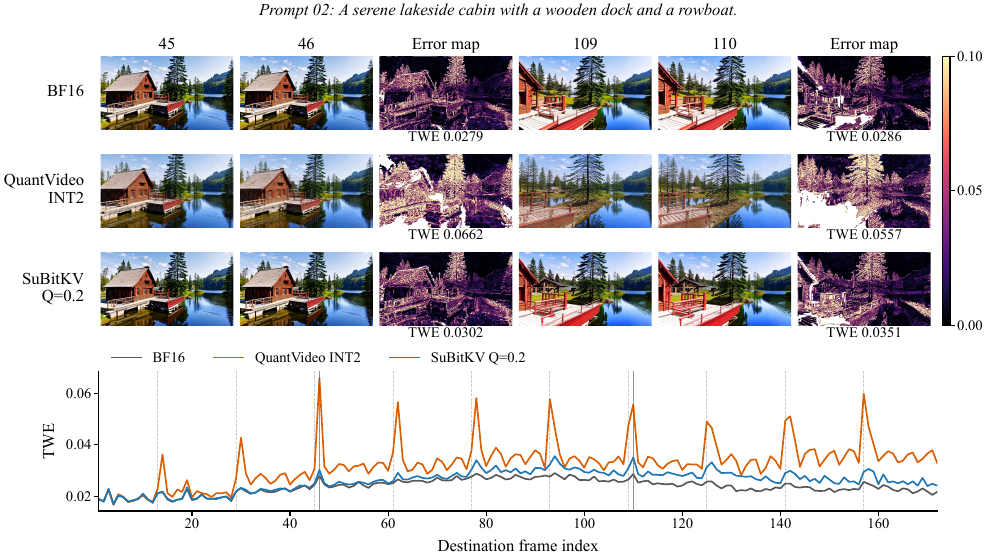}
\par\vspace{5pt}
\includegraphics[width=0.96\linewidth]{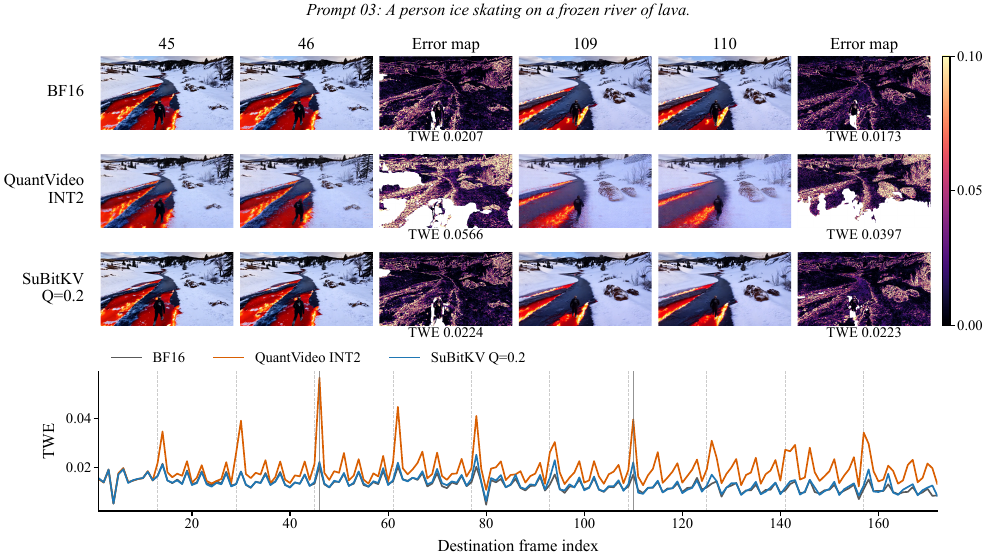}
\caption{\textbf{Lakeside-cabin and skating comparisons (prompts 02 and 03).}
Both examples use the fixed pairs $45\!\to\!46$ and $109\!\to\!110$.
Rows show BF16, QuantVideo INT2, and SuBitKV $Q=0.2$; each group contains
two frames and their motion-aligned error map. The shared color scale,
full TWE curves, and boundary markers follow
Figure~\ref{fig:appendix_qualitative_01}.}
\label{fig:appendix_qualitative_fixed_02_03}
\end{figure}

\end{document}